%% file: main.tex
\documentclass{article}
\usepackage{microtype}
\usepackage{graphicx}
\usepackage{subcaption}
\usepackage{booktabs}
\usepackage[hyperfootnotes=false]{hyperref}

\usepackage[preprint]{icml2027}
\usepackage{amsmath}
\usepackage{amssymb}
\usepackage{mathtools}
\usepackage{amsthm}
\newcommand{\historyplot}[1]{\includegraphics[width=\linewidth]{figures/#1.pdf}}
\usepackage[capitalize,noabbrev]{cleveref}
\theoremstyle{plain}
\newtheorem{theorem}{Theorem}[section]
\newtheorem{proposition}[theorem]{Proposition}

\icmltitlerunning{Understanding the Role of History in Time Series Foundation Models}
\begin{document}
\twocolumn[
  \icmltitle{Understanding the Role of History in Time Series Foundation Models}
  \icmlsetsymbol{corresponding}{*}
  \begin{icmlauthorlist}
    \icmlauthor{Xilin Dai}{cuhk}
    \icmlauthor{Wanxu Cai}{cuhk}
    \icmlauthor{Boya Zhang}{sjtu}
    \icmlauthor{Chi Zhang}{cuhk}
    \icmlauthor{Qiang Xu}{cuhk,corresponding}
  \end{icmlauthorlist}
  \icmlaffiliation{cuhk}{The Chinese University of Hong Kong}
  \icmlaffiliation{sjtu}{\mbox{Shanghai Jiao Tong University}}
  % Wanxu Cai: wxcai26@cse.cuhk.edu.hk
  % Boya Zhang: zby112200@sjtu.edu.cn
  % Chi Zhang: czhang26@cse.cuhk.edu.hk
  {\centering\footnotesize\texttt{\{xldai26, qxu\}@cse.cuhk.edu.hk}\par}
  \icmlkeywords{Time series forecasting, foundation models, in-context learning, system identification}
  \vskip 0.3in
  \begin{minipage}{\textwidth}
\centering
\captionsetup{type=figure,hypcap=false}
\historyplot{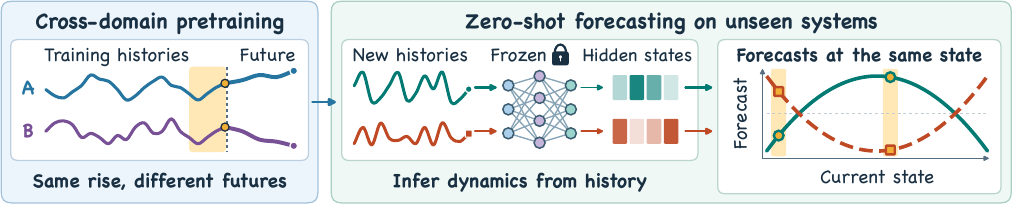}
\caption{\textbf{The same rise continues in A and reverses in B.} Both domains reward inferring the current system's dynamics from history. We hypothesize that pretraining teaches the model to represent these dynamics in its hidden states. Each curve shows how the frozen model should forecast as the current state varies, holding all earlier observations fixed.}
\label{fig:overview}
\end{minipage}\par\medskip
]
\makeatletter
\def\icmlcorrespondingauthor@text{Qiang Xu}
\makeatother
\printAffiliationsAndNotice{\raggedright}

\begin{abstract}
A time series foundation model can forecast across domains where the same recent trend calls for opposite predictions. Longer histories often help, but what does pretraining teach a model to do with them? We hypothesize that pretraining teaches a model to infer the current system's dynamics from past transitions. Its hidden states then guide forecasts at different current states. We test on intact histories from four held-out domains. Training a Transformer on three domains instead of one reduces mean error by 9.8\% with paired histories and 13.6\% after shuffling early segments during training. Pairing lowers error with both one and three training domains. In controlled systems, two groups of models learn from patterns with opposite correlations between pairs of states. The same history edit shifts the mean forecast difference at two other states in opposite directions. Regrouping the same training patterns changes both their span and their correlations. With explicit state bins, dense supervision and a shared lag, models trained on the wider sets cut next-step mean squared error by 22\% on unseen patterns given 256 observations.
\end{abstract}

\input{sections/introduction}
\input{sections/related_work}
\input{sections/theory_result}
\input{sections/real}
\input{sections/controlled}
\input{sections/patterns}
\input{sections/formation}
\input{sections/reread}
\input{sections/released}
\input{sections/discussion}

\clearpage

\input{main.bbl}
\clearpage
\appendix
\input{sections/real_appendix}
\input{sections/domain_appendix}
\input{sections/phase_appendix}
\input{sections/pattern_appendix}
\input{sections/formation_appendix}
\input{sections/related_appendix}
\end{document}

%% file: sections/introduction.tex
\section{Introduction}

Time series inform decisions in energy storage \citep{dai2025socnet,dai2026socgate}, transport and other fields. A time series foundation model (TSFM) can forecast demand, traffic and weather without fitting its weights to each new series \citep{timesfm2024,chronos2024,moirai2024}. What can these domains teach one another? A rise may continue in one series and reverse in another. Given only the rise, the model receives conflicting targets \citep{conflictposition}. Under squared loss, averaging them can erase the predictable signal.

A longer history can help identify the current system \citep{longcontext2026}. It shows what followed earlier rises in this series. \textbf{Different domains can demand opposite forecasts yet reward the same ability to infer dynamics from history.}

We call the relationship between a state and what follows it a \emph{transition pattern}. We hypothesize that cross-domain pretraining teaches a TSFM to infer this pattern from history and represent the current system's dynamics in its hidden states \citep{russin2025parallel,dai2026}. At test time, the frozen model should use one history to forecast at many current states, even for a pattern it has never seen (Figure~\ref{fig:overview}).

Training on more domains and seeing more varied transition patterns can have different effects. Mixing domains improves accuracy even when we shuffle early histories during training. To see how pretraining shapes the use of history, we change which states behave alike during training. We then test where the same change in history alters a frozen model's forecasts.

Our contributions are as follows.
\begin{itemize}
\item We derive how conflicting targets can reward a common use of history. On real series, we separate the gains from mixing domains and pairing histories with targets.
\item Pretraining shapes which states share evidence. Two sets of training patterns span six dimensions each but have opposite correlations between two pairs of states. The same edit at one pair shifts the mean forecast difference at the other in opposite directions. Regrouping patterns to change both dimension and correlations improves forecasts on unseen patterns at a shared lag.
\item A linear probe recovers a system parameter before forecasts track it accurately. Prior training speeds recovery of forecast accuracy even when probe scores are similar. In released TSFMs, earlier observations influence forecasts through different attention paths.
\end{itemize}

%% file: sections/related_work.tex
\section{Related Work}

\paragraph{Forecasting across domains.}
Both model size and history length affect TSFM accuracy \citep{shi2024scaling,yao2025towards,dai2026}. Longer histories can narrow the gap between models trained on one and many domains \citep{longcontext2026}. A model can exploit seasonality or copy a past segment \citep{nogales2026,parroting2026}. We vary both training domains and history pairing to distinguish their contributions. Appendix~\ref{app:related} discusses how the information available at forecast time changes the comparison.

\paragraph{Inferring dynamics from history.}
Models can infer dynamics from one trajectory \citep{forgione2023,sander2024incontext}, forecast from new states \citep{hemmer2025} and transfer across systems \citep{bao2026}. In regression, transfer depends on task diversity and the overlap between training and test tasks \citep{raventos2023,kwon2026diversity,letey2026alignment}. We fix the number of patterns per model and test patterns orthogonal to the training span. Editing past transitions reveals which states share evidence.

\paragraph{Information in hidden states.}
\citet{dai2026} propose that TSFMs infer transition patterns from history and test how changing hidden states affects forecasts. Interventions on attention heads also change forecasts \citep{bao2026redundancy}. Yet a model can encode a system parameter and barely use it \citep{yang2026}. In-context learning can emerge during training \citep{edelman2024induction} and later fade \citep{singh2023transient}. A new output layer can reveal what the model retains \citep{davari2022probing}. We track both the accuracy of a linear probe for a system parameter and the accuracy of forecasts at new states.

%% file: sections/theory_result.tex
\section{Learning to Infer Dynamics from History}
\label{sec:controlled}

\subsection{One history defines forecasts at many states}

Let $C$ contain the observations preceding the current state $x$. In system $D$, assume $x$ suffices to predict the next value in expectation. We describe the transition pattern by the conditional mean $\mu_D(x)$. A frozen model encodes $C$ in its hidden states. We call each current state supplied to the model a \emph{query}. The model can summarize $C$ or retrieve past transitions from the attention cache at query time. We test how closely its forecast $f_C(x)$ follows $\mu_D(x)$ as we vary $x$ and keep $C$ fixed.

For histories generated by systems $A$ and $B$, the desired forecast difference at $x$ is $\mu_A(x)-\mu_B(x)$. For opposite patterns it is $2\mu_A(x)$. A model that adds a history-dependent offset to a common forecast gives the same difference at every $x$. Centering the difference over states removes this offset. Tracking the remaining variation requires using information from the history together with the query.

\subsection{When conflicting domains reinforce learning}

\textbf{A feature whose effect changes sign across domains can give a consistent incentive to use past transitions.} An earlier transition $(U,V)$ and a target transition $(X,Y)$ come from systems $D_h$ and $D_f$ with the same marginal law. Given the two systems, assume the transitions are independent, both source states $U,X$ have distribution $P$, and the conditional means of $V,Y$ are $\mu_{D_h}(U),\mu_{D_f}(X)$, respectively. Let $b(x)=\mathbb E_D[\mu_D(x)]$ be the average pattern. For a feature $\phi$ with $\mathbb E_P[\phi^2]=1$, its coefficient in the deviation from $b$ is
\[
 a_D=\mathbb E_{X\sim P}[(\mu_D(X)-b(X))\phi(X)].
\]
For squared risk $R(f)=\mathbb E[(Y-f)^2]$, varying the weight $w$ in $b(X)+w\phi(X)$ gives zero derivative at $w=0$ because $\mathbb E_D[a_D]=0$. A positive coefficient in one system can cancel a negative one in another. Now use the earlier transition to estimate the coefficient for this particular history. The shared weight controls how strongly to trust that estimate.

\begin{proposition}[Training signal from a past transition]
\label{prop:signal}
Let $Z=(V-b(U))\phi(U)$ estimate the earlier system's coefficient and set $f_w=b(X)+wZ\phi(X)$. For finite risks,
\begin{equation}
 R(f_0)-R(f_w)=2w\mathbb E[a_{D_h}a_{D_f}]-w^2\mathbb E[Z^2].
 \label{eq:training}
\end{equation}
\end{proposition}

\begin{proof}
Given the systems, $Z$ and $(Y-b(X))\phi(X)$ are independent with means $a_{D_h}$ and $a_{D_f}$. Thus the cross term factors, and $\mathbb E[Z^2\phi(X)^2]=\mathbb E[Z^2]$ by the common unit mean square of $\phi$. Expanding the loss gives the identity.
\end{proof}

Matching the systems gives an initial slope of $2\mathbb E_D[a_D^2]$ for the gain. Opposite coefficients thus reinforce the incentive to increase $w$. Independent systems give zero slope at the same diversity. This incentive persists across a gap whenever the two transitions share the same system and satisfy the assumptions above. In our phase family the identity extends to transitions on a single chain (Appendix~\ref{app:phase}).

\subsection{Pattern coverage and transfer}
\label{sec:combination}

Domain labels group series by origin. A domain can contain many transition patterns, and domains can share patterns. For a collection of systems, the functions $\mu_D-b$ span a space of possible adjustments to the average forecast. We measure \emph{pattern coverage} by its dimension. Repeating a pattern increases its frequency. Adding a pattern whose deviation from $b$ lies outside this space creates a direction with a positive learning signal where previously every $a_D$ vanished.

Correlations also matter. If two states always have the same response in training, the model can use evidence from one to predict at the other. Reversing this association predicts the opposite change in the forecast when we edit the same transition. Independent variation across states instead rewards estimating their responses separately.

Consider two training collections with $b=0$ and a test pattern $\mu_D$ orthogonal to their combined span. Any linear combination $g_C$ of training patterns with coefficients fixed across queries obeys
\[
 \mathbb E_P[(\mu_D-g_C)^2]=
 \mathbb E_P[\mu_D^2]+\mathbb E_P[g_C^2].
\]
Predicting zero attains this bound. Taking $\phi$ along the test pattern gives $a_{D_h}=0$ for every training system $D_h$. The gain in Eq.~\eqref{eq:training} thus has zero initial slope for both collections. We test how well each trained model estimates responses in these new directions from history.

%% file: sections/real.tex
\section{What Transfers Across Domains}
\label{sec:real}

\begin{figure*}[t]
\centering
\historyplot{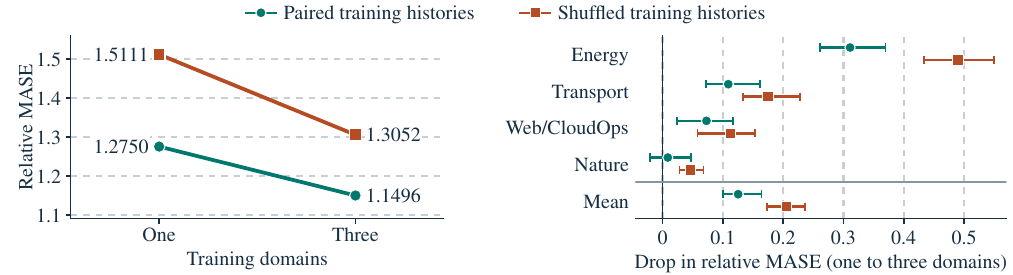}
\caption{\textbf{Paired training gives lower errors, while mixing domains helps more after shuffling.} Left, mean error on 21 tasks across four held-out domains (lower is better). We swap the first 416 observations as a block between matched training windows. The last 96 observations, targets and test inputs stay fixed. Right, the drop in error from one to three training domains for each held-out domain (higher is better). Markers show means and lines span three seeds. Each domain receives equal weight in the average.}
\label{fig:domains}
\end{figure*}

\textbf{A model benefits both from seeing more domains and from learning which history belongs to each target.} We compare these effects by changing the training examples while keeping the test history intact.

\subsection{Pairing each target with its own history}

We split 15 GIFT-Eval datasets \citep{gift2024} into five folds, keeping all frequencies of each dataset together. A patch Transformer with 545,000 parameters trains on four folds and forecasts 96 steps on the fifth. We compare 23 dataset--frequency tasks at common forecast origins. Error is mean absolute scaled error (MASE) \citep{hyndman2006accuracy} relative to a seasonal naive forecast. Lower is better.

We fix initialization, minibatch order, the last 96 observations and targets. In paired training the preceding 416 observations belong to the same window. In shuffled training we permute those segments within task, calendar phase and scale group. Both conditions see the same pool of segments.

\textbf{Pairing reduces error by 4.7\% on held-out datasets.} With the original 512 observations at test time, mean relative MASE falls from 1.029 to 0.981, improving on 18 of 23 tasks. Moving the early segment back by at least 512 steps during training alone preserves the 0.048 gain (1.023 to 0.975). The respective 95\% intervals from resampling datasets are $[0.004,0.104]$ and $[0.004,0.115]$. Excluding both Solar tasks leaves gains of 0.025 and 0.018 (Appendix~\ref{app:real}).

\subsection{Changing the source of the test history}
\label{sec:frozen}

On 20 of these tasks, we now replace the early 416 points at test time, matching calendar phase. With continuous training histories, pairing saves 0.054 on the original input. The gain vanishes with an older segment from the same series and becomes a 0.026 loss with another series. With a gap in training, pairing saves 0.061 on the original input and 0.011 on the older segment (Table~\ref{tab:source}).

\textbf{Released models benefit from the series' own past even across a gap.} Comparing the two discontinuous inputs, Chronos-2 \citep{chronos2_2025}, TimesFM~2.5 \citep{timesfm25} and Timestral-209M \citep{timestral} favor the same series on 15, 15 and 16 tasks. Mean errors fall by 0.052, 0.058 and 0.052. Extending the original input from 96 to 512 points on all 23 tasks reduces their errors by 20.4\%, 30.2\% and 30.9\%.

Predicting the median at the same calendar phase scores 0.868 on these 23 tasks, ahead of the small Transformer. The released models score 0.696, 0.753 and 0.692. Thus even a simple seasonal pattern can make a series' own past useful.

\subsection{Separating domain diversity from pairing}
\label{sec:domains}

\textbf{Mixing three domains and preserving the training pairs gives the lowest error among the four conditions.} To distinguish the two benefits, we now hold out entire domains. Four domains provide enough data to train on the same number of distinct windows. Each model sees 12,288 windows from one or all three remaining domains. The three single-domain models collectively see exactly the same examples as the three mixed models. We repeat the comparison with shuffled early segments, preserving the last 96 points and all targets.

We average errors over three models per task, then equally over tasks within domains and over domains (21 tasks, three seeds, original test inputs, Figure~\ref{fig:domains}).

\paragraph{Forecast accuracy.}
Mixing reduces error by 9.8\% with paired histories and 13.6\% with shuffled histories. The absolute reduction is larger after shuffling in all four domains and on 13 of 21 tasks. Folds share training data. The extra reduction averages 0.0805, ranging from 0.009 to 0.124 across seeds. With paired training, averaging three forecasts before scoring also favors mixing (1.039 versus 1.099). Shuffling preserves task and calendar phase, so seasonal patterns remain available. Under these domain weights the calendar median scores 0.884, ahead of all four training conditions.

\paragraph{Reliance on the original history.}
On 19 tasks, we replace the early test segment with another series, then measure the gain from restoring the original segment. With one training domain, paired training raises this gain from 0.0343 to 0.0712. With three, it raises the gain from 0.0219 to 0.1134. This increase is larger after mixing in all four domain averages and all three seed averages (Appendix~\ref{app:domains}). This comparison includes the cost of receiving a misleading history.

Mixing helps even after shuffling. Pairing increases sensitivity to the source of the test history, especially after mixing. To identify which transitions inform a forecast, we next control the dynamics directly.

%% file: sections/controlled.tex
\section{Inferring Dynamics from a Single History}
\label{sec:experiments}
\label{sec:phase}

\textbf{Pairing histories and targets from the same system improves forecasts on unseen transition patterns.} We train on raw observations with mean squared error (MSE) to the noisy successor. We then freeze the network and query each encoded history at many states.

\begin{figure*}[t]
\centering
\historyplot{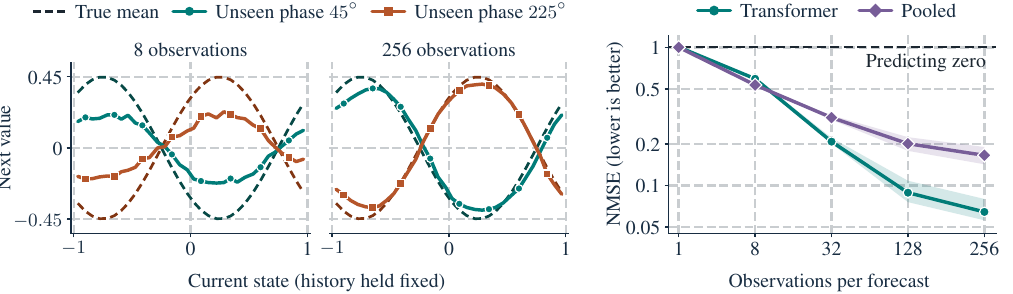}
\caption{\textbf{A longer history lets the Transformer recover opposite transition patterns at two unseen phases.} Left, we vary the current state over 32 values per history. Curves average 128 histories per phase and three seeds in 32 equal-count bins. Dashed curves show true means. Right, NMSE measures error relative to predicting zero across all four unseen phases. Both models use matched training. Lines show means and bands span three seeds on a log scale.}
\label{fig:phase}
\end{figure*}

\paragraph{Conflicting dynamics.}
For state $x\in[-1,1]$ and system phase $\varphi$, the next value has conditional mean
\begin{equation}
 \mu_\varphi(x) = 0.45\sin\!\big(\pi(x+1)+\varphi\big).
 \label{eq:phase}
\end{equation}
Its sign is positive with probability $1/2+\mu_\varphi(x)$ and its magnitude is independently uniform on $[0,1]$. Every phase preserves the same uniform state distribution. The training phases $0^\circ,90^\circ,180^\circ,270^\circ$ give both signs of two features, $\phi_1(x)=\sqrt{2}\sin(\pi(x+1))$ and $\phi_2(x)=\sqrt{2}\cos(\pi(x+1))$, up to scale. Their mean forecast is zero at every state.

\paragraph{Training.}
We train a three-layer causal Transformer and a pooled model that averages learned features of consecutive observations and their product. Each has about 100,000 parameters. We use three seeds and lengths $L$ from 1 to 256 including the query. With \emph{matched} histories, one phase governs history and target. With \emph{independent} histories, we redraw the history phase while keeping the terminal state and target fixed. A third control sees only $0^\circ$.

\paragraph{One history, many states.}
We test on $45^\circ,135^\circ,225^\circ,315^\circ$, all unseen. In 256 pairs, histories share a terminal state and have opposite transition patterns. We cache the attention keys and values or pooled features for the prefix, which ends just before that state. Replacing the terminal state breaks the last transition. We use the same 32 independent queries for both histories and also score the original state.

Normalized MSE (NMSE) divides squared error to the conditional mean by that of predicting zero. We also take the difference between paired forecasts and center it over queries to remove constant offsets. Let $\widehat\Delta$ and $\Delta$ denote these contrasts for forecasts and true means. Across pairs and queries, the fraction of variation explained is
\begin{equation}
 Q=1-\frac{\sum (\widehat\Delta-\Delta)^2}{\sum \Delta^2}.
 \label{eq:state-score}
\end{equation}

\paragraph{Forecasts at unseen phases.}
At $L=256$, matched training gives the Transformer $Q=0.963$ and the pooled model 0.880. Both controls score near zero (Table~\ref{tab:phase}). Relative to independent training, matching cuts the Transformer's MSE on noisy successors from 0.350 to 0.237. Its NMSE is 0.063 at natural states and 0.064 at replacement states.

As history grows from 8 to 256 observations, Transformer NMSE falls from 0.592 to 0.064 (Figure~\ref{fig:phase}). Given the two sinusoidal features, direct coefficient estimation achieves population NMSE 0.0155 at 256 observations (Appendix~\ref{app:phase}).

%% file: sections/patterns.tex
\section{How Training Patterns Shape Inference}
\label{sec:patterns}

A new phase combines two familiar features. We next test patterns outside the training span and ask which states share evidence.

\subsection{Exceptions to familiar patterns}

\textbf{A frozen Transformer follows the history even where a familiar pattern predicts the opposite sign.} Divide the magnitude of a scalar state into eight equal bins. In each bin a pattern specifies whether to keep or reverse the current sign. The next value follows this instruction with probability 0.9 and has independent uniform magnitude on $[0,1]$. Opposite patterns occur equally often. The model sees raw observations without bin boundaries.

We score the sign of the conditional mean, counting zero predictions as half correct. We reverse one bin of a familiar training pattern at test time. With 8 observations, choosing the most likely training pattern gives 56.3\% accuracy on that bin. With 256 it gives zero. Transformer accuracy rises from 60.0\% to 90.6\%, close to 91.7\% on unchanged bins (Table~\ref{tab:pattern-exceptions}).

We next test patterns orthogonal to the training span. We balance 32 queries by bin and sign. A post hoc analysis bounds sign accuracy at 75\% for linear combinations of training patterns with weights fixed across states. At $L=256$, the Transformer reaches 90.6\% from raw observations. Across six random assignments of signs and bins (layouts), 68 of 72 fits exceed the bound (Appendix~\ref{app:patterns}). Mean NMSE is 0.276. Including the test pattern in training lowers it to 0.228. Given bin boundaries, a simple per-bin estimate reaches 0.018 on the orthogonal patterns.

\begin{figure*}[t]
\centering
\historyplot{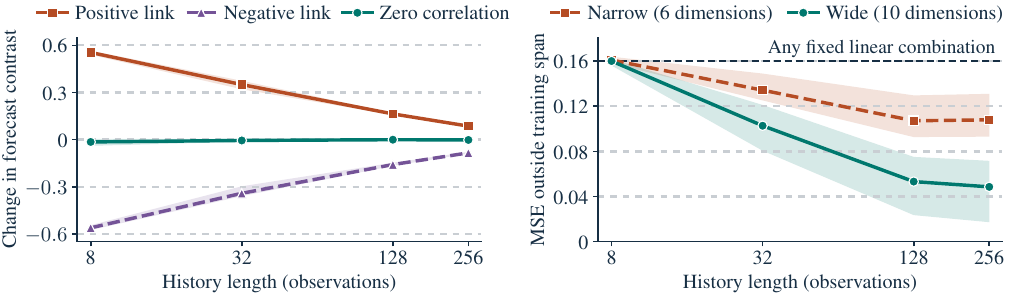}
\caption{\textbf{Training changes which states share evidence.} Left, the same history edit shifts the mean forecast contrast at two other states in opposite directions under positive and negative training correlations. Models share edits at each length. We redraw edit positions across lengths for the same 2,230 history and bin combinations. Right, on unedited histories shared by both groups, we measure MSE outside the combined training span. Any linear combination of training patterns with weights fixed across states scores 0.16 in this component. Lines average six layouts and bands span them.}
\label{fig:patterns}
\end{figure*}

\subsection{Regrouping the same patterns}

\textbf{Regrouping patterns changes how models use a long history.} An initial comparison with raw inputs and one target per window gave inconsistent gains. We therefore make the relevant states explicit and supervise each transition from the eighth observation onward. At lag one, the Transformer sees the sign and magnitude bin of each observation.

Each model trains on 20 patterns over 16 bins. Each of two narrow models sees patterns spanning six dimensions. Regrouping the same patterns across two wide models expands each span to ten dimensions. Collectively the narrow and wide models have identical exposure to every pattern. Test and training patterns disagree in exactly half the bins for every pairing. We use six new layouts and two initializations per layout.

\paragraph{Editing the evidence.}
We exploit a difference between the two \emph{equally narrow} collections. In one collection, whenever the pattern favors one bin over a second, it favors a third over a fourth by the same amount. In the other collection this link reverses. In both wide collections the two contrasts are uncorrelated. Regrouping thus changes both the dimension and the correlations among responses.

We take a history from a new system in which the first two bins have the same response after aligning signs. We swap which of two transitions, one per bin, violates the pattern. This flips the signs of the observations between the two transitions, preserving all magnitudes, other transition sign products and the query. Both histories are equally likely. For each pair we measure the change in forecast difference, aligning signs and dividing by twice the gap between opposite conditional means (Appendix~\ref{app:evidence}).

\textbf{The mean forecast contrast at the other two bins shifts in opposite directions in all six layouts.} At 256 observations the response at linked bins is about 90\% as large as at the edited bins themselves (Figure~\ref{fig:patterns}). For wide models the mean linked response is near zero. To check for cancellation, we also measure its absolute size on each edit. Narrow models respond about twice as strongly at linked bins as at unrelated bins. For wide models the two responses are similar, while the edited bins still elicit a strong response (Table~\ref{tab:bin-edits}).

\begin{table}[t]
\caption{\textbf{An edit affects specific states.} Mean responses at 256 observations across six layouts and two seeds. The first three rows show signed responses. The last two take absolute values before averaging. The two wide collections each have zero correlation between the edited and linked states.}
\label{tab:bin-edits}
\centering
\small
\begin{tabular*}{\columnwidth}{@{\extracolsep{\fill}}lrrrr@{}}
\toprule
&\multicolumn{2}{c}{Narrow} &\multicolumn{2}{c}{Wide}\\
\cmidrule(lr){2-3}\cmidrule(lr){4-5}
States & Positive & Negative & First & Second\\
\midrule
Edited & 0.09485 & 0.09570 & 0.11436 & 0.10291\\
Linked & 0.08524 & $-0.08516$ & $-0.00121$ & $-0.00030$\\
Unrelated & 0.00052 & 0.00003 & 0.00144 & 0.00141\\
$|\text{Linked}|$ & 0.09071 & 0.09024 & 0.04997 & 0.04598\\
$|\text{Unrelated}|$ & 0.04387 & 0.04265 & 0.04954 & 0.04630\\
\bottomrule
\end{tabular*}
\end{table}

\paragraph{Testing a prediction from familiar patterns.}
The reversal itself is consistent with mixing familiar patterns. Any linear combination with weights fixed across states forces the linked response to equal the edited response up to sign on \emph{every} edit. We checked this prediction after training. For the narrow models, the fraction of squared response off this line grows from 1.5\% at eight observations to 15.8\% at 256, increasing in every layout.

\paragraph{Inferring a new pattern.}
On the original histories, sign accuracy on new patterns is near chance for both groups at eight observations. At 256, narrow models reach 63.9\% and wide models 81.9\%. MSE on the noisy successor falls by 22\%, from 0.344 to 0.268. Both gains hold in every layout. Averaging the two narrow predictions gives 0.325. Voting by bin at the known lag reaches 100\% sign accuracy and 0.179 MSE (Table~\ref{tab:pattern-coverage}).

We examine the conditional means in a post hoc analysis. For each history we query all 16 bins with the observed final sign. We project forecasts onto the space orthogonal to all training patterns. This preserves the entire true response. At eight observations, both groups score near the zero predictor's MSE of 0.16. At 256, this error falls to 0.108 for narrow models and 0.049 for wide ones. The gap widens in every layout. This component accounts for 81.6\% of the reduction in query MSE at 256 observations. Grouping the same errors by bin pair shows that most of the gain comes from estimating the pair means more accurately (Appendix~\ref{app:evidence}).

\paragraph{Timing limits transfer.}
In a separate experiment we train on one or two of lags 4, 5 and 6. Models exceed 99.9\% sign accuracy on familiar assignments but fall to chance at a held-out lag. Even moving a familiar pattern to the other familiar lag yields only 49.9\%. An estimator given the three candidate lags recovers the direction from the same histories (Table~\ref{tab:pattern-lags}).

%% file: sections/formation.tex
\begin{figure*}[t]
\centering
\historyplot{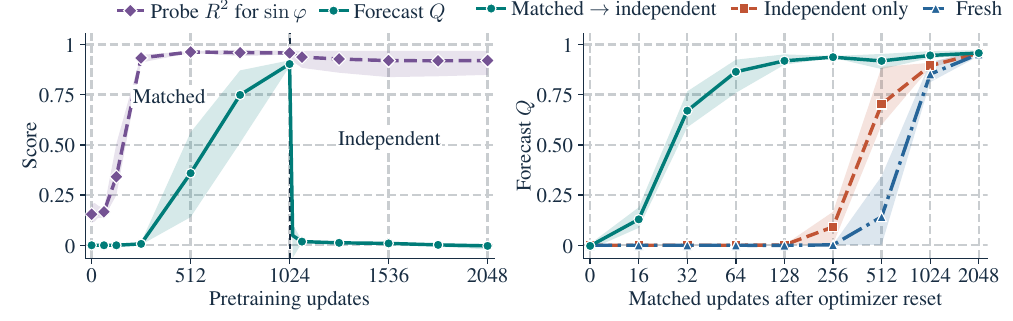}
\caption{\textbf{The probe still recovers $\sin\varphi$ after forecast accuracy falls.} Left, we switch from matched to independent histories at update 1,024. Probe $R^2$ measures the fraction of variance in $\sin\varphi$ explained by attention keys and values. Forecast $Q$ measures how well forecasts track differences in true means across states. Right, after the optimizer reset at update 2,048, all models receive identical matched batches. The previously matched model recovers fastest. Lines show means and bands span three seeds.}
\label{fig:formation}
\end{figure*}

\section{How Pretraining Shapes the Use of History}
\label{sec:formation}

\subsection{Decoding a system parameter and forecasting}

We test the Transformer from Section~\ref{sec:phase} on 128 pairs of histories with phases $\pm\theta$ for each $\theta\in\{22.5^\circ,45^\circ,67.5^\circ\}$. At the shared endpoint $x_*=\pm0.5$, both phases give the same distribution for the next state. We draw 32 queries from it. At each query $x$, the difference in conditional means is $0.9\sin\theta\cos(\pi(x+1))$.

The paired phases share $\cos\varphi$ and have opposite values of $\sin\varphi$. At each checkpoint we fit a linear probe for $\sin\varphi$ on the final layer's attention keys and values averaged over the 254 positions before the endpoint. We test on fresh histories at 12 unseen phases.

\textbf{The probe recovers $\sin\varphi$ before forecasts track the pattern.} After 256 matched updates, the probe explains 93.3\% of the variation in $\sin\varphi$, yet forecasts score $Q=0.007$. By update 1,024, $Q$ reaches 0.902. Switching to independent histories drives it down to 0.048 within 16 updates (Figure~\ref{fig:formation}). At update 2,048, $Q=-0.003$ but the probe still recovers $\sin\varphi$ ($R^2=0.920$, versus 0.152 after independent training alone).

At this checkpoint, affine calibration of the original forecast recovers part of the signal ($Q=0.225$). A new linear output layer on the frozen hidden state after the query reaches $Q=0.668$ on unseen phases. Both fits use the same 8,192 noisy successors from training phases. The new layer's $Q$ ranges from 0.237 to 0.891 across seeds (Table~\ref{tab:readout}).

\subsection{Relearning to use history}

\textbf{Prior matched training speeds recovery.} At update 2,048 we reset the optimizer and train all models on identical matched batches at the same learning rates. After 64 updates the previously matched model reaches $Q=0.864$. Models starting from independent training alone or fresh weights score near zero.

After 256 updates, the previously matched, independent and fresh models have similar probe scores ($R^2=0.961,0.960,0.946$). Their forecasts still differ sharply ($Q=0.936,0.091,0.002$). After 2,048 updates all three exceed 0.95 in $Q$ (Appendix~\ref{app:formation}).

%% file: sections/reread.tex
\section{How History Reaches the Forecast}
\label{sec:released}

We test whether a query reads earlier observations directly or uses information they leave in more recent hidden states.

\subsection{Using history at a new state}
\label{sec:reread}

After the first 64 updates of recovery, we exchange attention keys and values between histories with a shared endpoint. Across the 384 pairs in Section~\ref{sec:formation}, we compare the resulting forecast change with the difference in true means. Exchanging the 254 earlier positions gives $Q=0.860$, versus 0.022 for the endpoint alone. The model draws most of its response from earlier positions (Appendix~\ref{app:formation}).

%% file: sections/released.tex
\subsection{Two paths through attention on real series}

\textbf{Restoring earlier information through the recent block helps TimesFM~2.5 more than Timestral.} We exchange keys and values \citep{zhang2024patching} on the same 20 tasks as in Section~\ref{sec:frozen}.

\begin{figure}[t]
\centering
\includegraphics[width=\columnwidth]{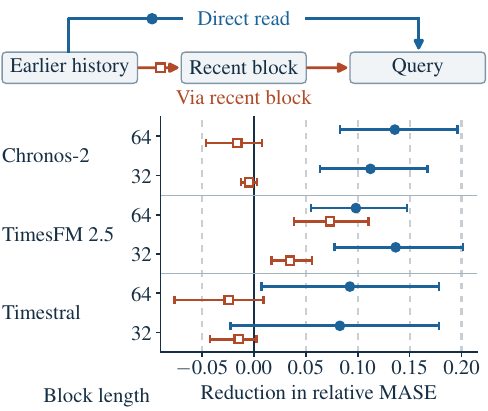}
\caption{\textbf{Earlier observations affect forecasts through different paths under controlled normalization and attention.} Positive values indicate lower relative MASE after replacing another series with the original segment on the direct path (circles) or via the recent block (squares). Both paths stay open. We average equally over the two sources on the other path. Intervals resample 13 datasets covering 20 tasks (95\%). Blocks of 64 and 32 leave 32 and 64 points for the query.}
\label{fig:memory}
\end{figure}

\paragraph{Exchanging keys and values.}
We normalize all inputs using the same final 96 observations and disable internal rescaling. For Timestral we also disable scale updates and output clipping. The preceding 416 come from the original history or another series. These early positions attend within their segment. The next 64 can read them. We recompute the final 32 query positions for all four combinations of early and recent sources, keeping each choice fixed across layers. We retain causal masks in TimesFM~2.5 and Timestral. Restricting bidirectional attention raises Chronos-2 error from 0.724 to 0.798.

\paragraph{Where useful information travels.}
Restoring the original source on the direct path helps all three models on average (Figure~\ref{fig:memory}). Restoring the recent block also saves 0.073 in TimesFM~2.5. Even with the original history directly available, the block saves 0.043 (95\% interval $[0.020,0.069]$), compared with 0.005 in Chronos-2 and $-0.003$ in Timestral (Table~\ref{tab:restoration}). Averaged over both direct sources, this gain is 0.098 larger in TimesFM~2.5 than in Timestral (post hoc paired interval $[0.034,0.172]$). The difference persists with a 32-point block.

\paragraph{Information about the series.}
To separate series identity from continuity, we compare two older segments matched by calendar phase. One comes from the target series and one from another series. Both break continuity. We restore the target series on the recent path, averaging the gain over both direct sources.

With a 64-point block, relative MASE falls by 0.026 in TimesFM~2.5 (95\% interval $[0.010,0.045]$), compared with $-0.006$ in Chronos-2 and 0.001 in Timestral. With 32 points, TimesFM~2.5 still gains 0.012 $[0.003,0.023]$. It improves on 17 of 20 tasks at each block length. The recent inputs stay identical. The gain comes from what their hidden states carry about the earlier segment.

%% file: sections/discussion.tex
\section{Discussion}

\paragraph{What crosses domain boundaries.}
A rise can precede opposite outcomes in two domains. Both reward checking what followed similar rises in the current series. Under Proposition~\ref{prop:signal}, the more a feature's effect varies across systems, the stronger the initial incentive to estimate it from past transitions.

\paragraph{Which states share evidence.}
Pretraining shapes where a model applies this evidence. The same edit raises a forecast contrast in one network and lowers it in another. This transfer depends on timing. A familiar pattern at a different familiar lag gives chance accuracy.

\paragraph{Comparing pretraining corpora.}
Mixing domains improves accuracy even with shuffled training histories. Pairing also increases the benefit of restoring the original history, especially after mixing domains. Measure error on new series, then hold recent observations fixed and vary which history accompanies them. Where the transition pattern is known, test whether the model follows the current history when a familiar association breaks.

\paragraph{A predictive model in the hidden states.}
In controlled systems, a frozen model infers a new transition pattern from one history. The model can retrieve transitions that match the query. Given the state bins and lag, a simple count of past transitions even outperforms the Transformer. In the phase experiment, a linear probe recovers a system parameter hundreds of updates before forecasts track the transition pattern accurately. In released models, earlier observations can influence predictions through the hidden states of identical recent inputs. Which dynamics those states represent in a real series remains an open question.

\section{Conclusion}
Different domains can demand opposite forecasts yet reward the same ability to infer dynamics from history. In real series, both domain diversity and pairing histories with targets improve transfer. In two six-dimensional sets with opposite training correlations, the same edit shifts the mean forecast difference at other states in opposite directions. Regrouping patterns changes both dimension and correlations. With explicit state bins, dense supervision and a shared lag, the wider sets improve forecasts of unseen patterns from long histories.

%% file: sections/real_appendix.tex
\section{Experiments on Real Histories}
\label{app:real}

\subsection{Training across datasets}

\paragraph{Tasks and forecast origins.}
We use 23 dataset--frequency tasks from 15 datasets in GIFT-Eval \citep{gift2024} (revision \texttt{30841734ac5c}). The five-minute tasks are Bitbrains Fast Storage, Bitbrains Random, Bizitobs L2C and Loop Seattle. Ten-minute tasks are Jena Weather and Solar. Fifteen-minute tasks are Electricity, ETT1, ETT2 and SZ Taxi. Hourly tasks are Bizitobs L2C, Electricity, ETT1, ETT2, Jena Weather, KDD Cup 2018, Loop Seattle, M Dense and Solar. Daily tasks are Hierarchical Sales, Saugeen and US Births. Saugeen also contributes a weekly task.

We fix forecast origins 720 steps apart and score the first 96 steps after each origin. For a task whose shortest series has length $n_{\min}$, the number of origins per series is
\[
 W=\min\{20,\max\{1,\lceil 0.1n_{\min}/720\rceil\}\}.
\]
Series $i$ has length $n_i$. At origin $k$, where $0\le k<W$, the available history contains $n_i-720(W-k)$ observations. Both input lengths use the same targets. We scale absolute errors by the mean absolute seasonal difference for that variable over its full available history before imputation. We average valid scaled errors over variables, origins and target steps and divide by the seasonal naive MASE on the same targets.

\paragraph{Examples and folds.}
We group all frequencies from a dataset, keep ETT1 and ETT2 together, and assign the groups in decreasing order of task count to the fold with the fewest tasks so far. The held-out groups are as follows.
\begin{enumerate}
\item ETT1, ETT2, M Dense.
\item Bizitobs L2C, Saugeen, SZ Taxi.
\item Electricity, Solar, US Births.
\item Bitbrains Fast Storage, Hierarchical Sales, Jena Weather.
\item Bitbrains Random, KDD Cup 2018, Loop Seattle.
\end{enumerate}
Each trained network makes predictions only for its held-out fold. The three released models use the same test windows with their published weights. Dataset exclusion during training applies to the networks we train here.

We treat each scalar series separately. A test example has an early segment of length 416, a recent segment of length 96 and a target of length 96. We linearly interpolate inside each input segment separately, extending the nearest observation to missing ends. Scoring requires at least one observation in each segment, a positive finite seasonal scale and observed targets. Of 24,456 series--origin pairs, 24,087 contribute 2,309,422 observed targets. Every condition uses the same scale and seasonal naive denominator from the unmodified history. We first average the scores of three seeds within each task. Error bars resample datasets with all their frequencies 10,000 times and take the 2.5th and 97.5th percentiles of the task mean, conditional on the trained models.

\paragraph{Pair construction.}
For each source task, we sample scalar series and then origins uniformly with replacement before the first test origin. We require a full target, a usable early and recent segment and an additional window for the gap condition. The latter moves the 512 observations back by the smallest whole number of calendar periods covering 512 steps. A period is a day for subdaily series, a week for daily series and 52 weeks for weekly series. We map the earlier window to the scale of the recipient using the means and standard deviations of their respective last 96 observations. Only its first 416 values enter the gap condition.

We draw 8,192 windows per eligible task. Hierarchical Sales has insufficient training history for the gap condition and contributes only to evaluation. Within each task and calendar phase, we sort examples by the standard deviation of the recent observations and divide them into groups of approximately 64. A one-to-one assignment favors different series. For a donor from the same series, both donor windows must avoid the recipient's entire input and target. We remove unpaired examples from every training condition. The five folds together contain a pool of 172,050 windows before excluding each test fold. The permutation preserves the pool of early segments, with minibatches drawn with replacement. We verify equal initialization, row order, recent observations and targets across conditions within each seed and fold.

\paragraph{Architecture and optimization.}
The causal Transformer has 544,736 parameters, four layers, four heads, width 128, rotary positions and nonoverlapping patches of 16 observations. A linear head on the last patch predicts 96 values. We center inputs and targets using the mean of the recent segment and scale by its population standard deviation, floored at $10^{-5}$. We clip standardized inputs to $[-10,10]$. Short-only training zeros the standardized prefix. In this five-fold experiment we use 2,500 AdamW updates, batch size 256, weight decay 0.01, gradient norm clipping at one, and smooth absolute loss with a quadratic region up to one. The learning rate warms up over 128 steps to approximately 0.001 and follows a cosine schedule to 0.0001. Seeds are 71, 72 and 73.

\paragraph{Variation across tasks.}
Pairing reduces relative MASE by 0.0482 with continuous training histories (95\% interval $[0.0038,0.1041]$) and 0.0482 with a gap ($[0.0043,0.1148]$). Continuous training gains range from $-0.101$ on hourly ETT2 to 0.403 on ten-minute Solar. Excluding both Solar tasks leaves mean gains of 0.025 and 0.018. Restricting the analysis to fully observed inputs gives gains of 0.056 and 0.045 across 22 tasks. The short-only model scores 1.083. The calendar median uses every observation at the corresponding phase within the 512 input points.

\subsection{Changing earlier observations at test time}

\paragraph{Sources.}
For each forecast we look for an earlier 512-point window of the same series and one of another scalar series from the same task. They end at the relevant calendar phase, at least 512 steps before the first test origin. We require at least 90\% coverage, observed values in both parts and a recent standard deviation above $10^{-5}$. We standardize each candidate by its last 96 values and exclude candidates whose first 416 values exceed 20 in absolute standardized units. We compare candidates by the mean, standard deviation and last value of this standardized segment, the log scale of its final 96 observations, and the absolute cosine between consecutive changes of eight-point averages. For the cosine we use successive changes over eight steps, evaluated at each possible offset. We divide these features by $1,1,1,2,0.25$ respectively and choose the nearest other series in Euclidean distance. We map the first 416 values to the recipient's recent scale. Both replacement conditions require at least 90\% coverage in the recipient's recent segment and a standard deviation above $10^{-5}$.

The resulting comparison covers 19,905 windows from 13 datasets. All three sources use the same windows. The difference between two training conditions can reflect both the value of the original segment and sensitivity to substitution. Table~\ref{tab:source} gives the underlying errors.

\begin{table}[t]
\caption{Relative MASE on the same 20 tasks. Original keeps the true earlier observations. Older uses another time in the same series. Other uses a different series. The last three rows use the models' native normalization.}
\label{tab:source}
\centering
\begin{tabular*}{\columnwidth}{@{\extracolsep{\fill}}lrrr@{}}
\toprule
Training or model & Original & Older & Other \\
\midrule
Paired & 1.020 & 1.081 & 1.110\\
Shuffled & 1.073 & 1.081 & 1.084\\
Paired with gap & 1.007 & 1.062 & 1.094\\
Shuffled with gap & 1.068 & 1.073 & 1.080\\
Chronos-2 & 0.719 & 0.831 & 0.883\\
TimesFM 2.5 & 0.783 & 0.917 & 0.975\\
Timestral & 0.718 & 0.823 & 0.875\\
\bottomrule
\end{tabular*}
\end{table}

Using only recent observations scores 0.922, 1.156 and 1.076 in the last three rows. In Timestral, extending the original history from 96 to 512 points helps on 21 of all 23 tasks. In our Transformer, pairing increases the same-series advantage over shuffled training by 0.027 $[0.007,0.052]$ with continuous examples and 0.025 $[0.010,0.044]$ with a gap.

\subsection{Following information through attention}
\label{app:realpaths}

\paragraph{Inputs and predictions.}
We use the same 19,905 windows as in the source comparison. Each window is processed independently. Chronos-2 predicts six 16-step patches and TimesFM~2.5 predicts a block of 128 steps, of which we score the first 96. Timestral predicts three 32-step patches directly. It averages the median forecast with the sign-reversed forecast on negated inputs. Its native pipeline uses causal normalization, updates scale across forecast patches and clips outputs. For interventions we standardize by the last 96 points and clip inputs at $\pm10$. We disable internal rescaling and, in Timestral, output clipping and scale updates. Switching the older segment to another series increases error by 0.060, 0.057 and 0.023, respectively.

\paragraph{Blocking access.}
We split the final 96 observations into a block of 64 and a query of 32. The query includes forecast tokens where present and the Chronos-2 register. Early positions read only the early segment. The recent block reads itself and optionally the early segment. The query can read the recent block, its own positions and optionally the early segment. Native causality is always respected. The four combinations give Table~\ref{tab:access}. The two paths together lower error by 26.0\%, 25.6\% and 22.4\% relative to closing both. The models distribute this benefit differently.

\begin{table}[t]
\caption{Relative MASE under controlled attention. Each row specifies which positions can read the earliest 416 observations.}
\label{tab:access}
\centering
\begin{tabular*}{\columnwidth}{@{\extracolsep{\fill}}lrrr@{}}
\toprule
Access & Chronos-2 & TimesFM 2.5 & Timestral\\
\midrule
Neither & 1.078 & 1.119 & 1.133\\
Recent only & 1.055 & 0.916 & 1.292\\
Query only & 0.809 & 0.952 & 0.881\\
Both & 0.798 & 0.832 & 0.879\\
\bottomrule
\end{tabular*}
\end{table}

\paragraph{Changing sources with both paths open.}
We then test whether the information on each path matters when all positions remain visible. For each of the three history sources, we compute keys and values for the early and recent blocks. We recompute the query at the original positions for all nine source combinations. Timestral uses parallel copies of the blocks with a mask selecting the appropriate keys and values at each layer. Using one source for both paths recovers the corresponding forecast within $2.3\times10^{-4}$ recent standard deviations across models. We also repeat the comparison with 32 observations in the recent block and 64 in the query.

For two sources, let $E_{ij}$ denote error with source $i$ for direct access and $j$ for the recent block. Use 0 for another series and 1 for the original series. The mean gain through direct access is
\[
\tfrac12[(E_{00}-E_{10})+(E_{01}-E_{11})].
\]
Exchanging indices gives the gain through the recent block. The two sum to $E_{00}-E_{11}$. This averages both orders of restoration. With 64 observations in the recent block, Chronos-2 gains 0.136 $[0.083,0.196]$ directly and $-0.016$ $[-0.046,0.008]$ through the block. TimesFM~2.5 gains 0.098 $[0.055,0.148]$ directly and 0.073 $[0.039,0.110]$ through the block. Timestral gains 0.092 $[0.007,0.179]$ and $-0.024$ $[-0.076,0.009]$.

\begin{table}[t]
\caption{Relative MASE with both paths open. Each column specifies the source on the direct path first and the recent path second. Source 1 is the original segment and 0 is another series. All gains use unrounded scores.}
\label{tab:restoration}
\centering
\begin{tabular*}{\columnwidth}{@{\extracolsep{\fill}}lrrrr@{}}
\toprule
Model & $E_{11}$ & $E_{10}$ & $E_{01}$ & $E_{00}$\\
\midrule
Chronos-2 & 0.7977 & 0.8024 & 0.9541 & 0.9176\\
TimesFM 2.5 & 0.8324 & 0.8750 & 0.9001 & 1.0038\\
Timestral & 0.8794 & 0.8759 & 0.9927 & 0.9476\\
\bottomrule
\end{tabular*}
\end{table}

Table~\ref{tab:restoration} also gives the gains when the other path already has the original history. Restoring the original source on the direct path then saves 0.156 $[0.098,0.217]$, 0.068 $[0.037,0.103]$ and 0.113 $[0.038,0.197]$ in table order. Restoring it on the recent path saves 0.005 $[-0.010,0.018]$, 0.043 $[0.020,0.069]$ and $-0.003$ $[-0.038,0.016]$.

We compare models by subtracting their gains on each task before resampling datasets. Averaging over both direct sources, the recent path contributes 0.098 more in TimesFM~2.5 than in Timestral $[0.034,0.172]$ and 0.089 more than in Chronos-2 $[0.041,0.141]$. With a 32-point block these differences are 0.050 $[0.020,0.084]$ and 0.040 $[0.021,0.060]$.

Replacing source 1 with a different time in the same series removes the original join for both sources. Direct and recent gains are 0.053 and $-0.006$ for Chronos-2, 0.032 and 0.026 for TimesFM~2.5, and 0.023 and 0.001 for Timestral. With a 32-point block the corresponding pairs are (0.046, $-0.005$), (0.045, 0.012) and (0.023, 0.000).

%% file: sections/domain_appendix.tex
\subsection{Mixing domains and pairing histories}
\label{app:domains}

In every held-out domain, mixing training domains helped more after shuffling histories (Table~\ref{tab:domainbreakdown}). With paired histories, mixing saved 0.311 in Energy but only 0.009 in Nature.

\paragraph{Training sets.}
Four GIFT-Eval domains have at least two eligible training datasets each. We use every frequency listed in Appendix~\ref{app:real} for the following groups. Energy contains Electricity, ETT1, ETT2 and Solar (eight tasks). Nature contains Jena Weather, KDD Cup 2018 and Saugeen (five). Transport contains Loop Seattle, M Dense and SZ Taxi (four). Web/CloudOps contains Bitbrains Fast Storage, Bitbrains Random and Bizitobs L2C (four).

\paragraph{Matching examples.} We visit donor pairs from the continuous training pool in random order, skipping repeated origins within each task and series, then sample 6,144 pairs per domain (seed 20261227). Each pair shares a task, calendar phase and recent scale group. Within a series, paired origins are at least 608 steps apart. Shuffling swaps only the first 416 standardized values within each pair.

We split each domain into three blocks of 4,096 windows, keeping pairs together. Holding out one domain leaves three sources. Each single-domain model takes all three blocks from one source. Each mixed model takes one block per source. Cycling sources across block positions gives both groups of three models the same windows at each minibatch position. Each seed fixes initialization and order. We use the same Transformer and optimizer as above for 52 epochs over 12,288 windows (2,496 updates, batch size 256). Reusing single-domain models across folds gives four single-domain and twelve mixed models per condition and seed, or 96 fits.

\begin{table}[t]
\caption{Relative MASE by held-out domain. Lower is better. One and three count training domains. The interaction is the gain from mixing (one minus three) with paired histories minus that with shuffled histories, computed before rounding.}
\label{tab:domainbreakdown}
\centering
\small
\begin{tabular*}{\columnwidth}{@{\extracolsep{\fill}}lrrrrr@{}}
\toprule
& \multicolumn{2}{c}{Paired} & \multicolumn{2}{c}{Shuffled} & \\
\cmidrule(lr){2-3}\cmidrule(lr){4-5}
Domain & 1 & 3 & 1 & 3 & Interaction\\
\midrule
Energy & 2.026 & 1.715 & 2.517 & 2.027 & $-0.179$\\
Nature & 0.903 & 0.894 & 0.961 & 0.915 & $-0.037$\\
Transport & 1.136 & 1.027 & 1.353 & 1.178 & $-0.066$\\
Web/CloudOps & 1.035 & 0.962 & 1.213 & 1.100 & $-0.040$\\
\bottomrule
\end{tabular*}
\end{table}

\paragraph{Variation across domains and seeds.}
Figure~\ref{fig:domains} averages errors over three models per task, then equally over tasks within domains, domains and seeds. Across 23,967 test windows, the interaction is negative on 13 tasks and positive on eight. It is $-0.109$, $-0.124$ and $-0.009$ for seeds 71, 72 and 73. Folds share training data. Omitting one domain at a time gives $-0.095$ to $-0.048$. Weighting the 21 tasks equally gives $-0.097$, or $-0.092$ including US Births and Hierarchical Sales after averaging folds within tasks.

\paragraph{Forecast averaging.}
Averaging three predictions before scoring gives an interaction of $-0.055$. With paired training the single-domain ensemble (1.099) beats the mean score of individual mixed models (1.150) but trails the mixed ensemble (1.039). Under the same domain weights the calendar median scores 0.884 and seasonal naive scores 1.

\paragraph{Replacing the test history.}
Both substitutions in Table~\ref{tab:source} are available on 19,800 windows from 19 tasks, excluding the two Saugeen tasks. For single-domain models, restoring the original segment in place of another series saves 0.0712 after paired training and 0.0343 after shuffling. Mixed models save 0.1134 and 0.0219. Pairing thus adds 0.0369 to the benefit of restoration for one source and 0.0915 for three. The difference is 0.0547 before rounding the individual gains. It is positive in all four domain averages, all three seed averages and nine of the twelve domain--seed combinations. Starting from an older segment of the same series gives 0.0425, positive in three domain averages and two seed averages. Both contrasts include sensitivity to substitution.

\paragraph{Recent scale.}
In 488 of 49,152 training windows, the final 96 inputs are constant and the target departs from that value. With a scale floor of $10^{-5}$ and unclipped targets, these windows contribute 99.98\% of the standardized loss for a forecast fixed at the recent mean. The smooth absolute loss caps the derivative magnitude with respect to each standardized prediction at one. With training unchanged, excluding the 937 test windows at the floor leaves the interaction at $-0.0805$.

%% file: sections/phase_appendix.tex
\section{Generalization Across Phases}
\label{app:phase}

\paragraph{Sampling.}
This study uses lag one and horizon one to isolate inference of the transition pattern. Matched and independent training sample the four training phases in Section~\ref{sec:phase} uniformly. We draw a uniform terminal state and generate the earlier observations in reverse order. The reverse density of $x$ given successor $y$ is proportional to $1+2\,\mathrm{sign}(y)\mu_\varphi(x)$. For a uniform candidate $x$, we accept it with probability $1/2+\mathrm{sign}(y)\mu_\varphi(x)$. If rejected, we shift the unit coordinate $(x+1)/2$ by one half modulo one. In the independent condition the phase of the preceding transitions is drawn independently of the future phase. They agree by chance one quarter of the time. We use identical draws of the final state and future for independent and matched training.

\paragraph{The training signal on a single chain.}
For the phase model, Proposition~\ref{prop:signal} also holds when the earlier transition and the target are on the same chain. Take $\phi$ to be either feature from Section~\ref{sec:phase}. Let $\mathcal F$ denote the history before $X$, including the complete transition $(U,V)$ used for $Z=V\phi(U)$. Given $\mathcal F$ and the two phases $D_h,D_f$, the law of $X$ is a mixture of uniforms on $[-1,0]$ and $[0,1]$. Both $\mu_{D_f}\phi$ and $\phi^2$ have period one since each factor changes sign when $x$ increases by one. Their averages on the two halves coincide, giving
\begin{align*}
 \mathbb E[Y\phi(X)\mid\mathcal F,D_h,D_f]&=a_{D_f},\\
 \mathbb E[\phi(X)^2\mid\mathcal F,D_h,D_f]&=1 .
\end{align*}
Since $\mathbb E[Z\mid D_h,D_f]=a_{D_h}$, the loss expansion gives Eq.~\eqref{eq:training} with $b=0$. Under matched training $\mathbb E_D[a_D^2]=0.45^2/4$ for each feature. Independent phases make the linear term zero.

\begin{table}[t]
\caption{Original phases are the four training phases. The single-phase control trains on $0^\circ$ alone. Three-seed means at $L=256$. Higher $Q$ and lower NMSE are better. We round $|Q|<0.001$ to zero.}
\label{tab:phase}
\centering
\small
\begin{tabular*}{\columnwidth}{@{\extracolsep{\fill}}llrrr@{}}
\toprule
& & Original & \multicolumn{2}{c}{New phases} \\
\cmidrule(lr){3-3}\cmidrule(l){4-5}
Model & Training & $Q$ & $Q$ & NMSE\\
\midrule
Transformer & One phase & 0 & 0 & 1.979\\
& Independent & 0 & 0 & 1.002\\
& Matched & 0.987 & 0.963 & 0.064\\
\midrule
Pooled & One phase & 0 & 0 & 1.993\\
& Independent & 0 & 0 & 1.000\\
& Matched & 0.998 & 0.880 & 0.165\\
\bottomrule
\end{tabular*}
\end{table}

\paragraph{Models.}
The causal Transformer has 100,737 parameters. A linear map embeds a scalar as 64 features. Each of three blocks applies pre-normalization, rotary positions, four attention heads and a two-layer feedforward network of inner width 128 with Gaussian error linear units (GELU). A final layer normalization and a linear map predict one scalar. Each independent query attends to the same prefix cache and itself. The pooled network has 100,097 parameters. Its encoder maps $[u,v,uv]$ for each transition in the prefix to 128 features with a three-layer network. An average followed by layer normalization and a linear map gives a scale and shift for query features. We pool a zero vector when there are no complete prefix transitions. At $L=256$ we cache 255 prefix observations containing 254 complete transitions. Only the final query changes.

\paragraph{Training.}
Each model sees 4,096 updates of 256 sequences from scratch at each of seeds 71--73. Each block of eight updates uses a random permutation of lengths $1,8,32,32,128,128,256,256$. Each length includes its query. We minimize squared error on a sampled successor. AdamW uses weight decay 0.01, unit gradient clipping and a peak rate of 0.001 with 128 warmup steps and cosine decay to one tenth. We score the final weights. At length one both models see only the query.

\paragraph{Evaluation.}
The test seed is 731904. Each of the four opposite-phase pairs (two original and two unseen) provides 128 independent trajectory pairs. Pair members share the same terminal and 32 fresh uniform states. Shorter lengths use suffixes of the same trajectories. Each query starts from the same cache and has no access to any other query. Raw forecasts on natural terminal states use the sampled continuation and retain the original last transition. In contrast, replacing the state deliberately breaks that transition. For each score we pool squared errors over the indicated pairs and states before dividing, then average the three seed scores. For intervals we resample whole trajectory pairs 2,000 times within each phase pair, reusing indices across seeds and models. These intervals condition on the three trained models and the phases.

\begin{table*}[t]
\centering
\caption{Held-out phases at length 256. Errors to conditional means on new and natural states are relative to predicting zero. Future MSE compares the forecast with the noisy continuation at the natural state.}
\label{tab:phase-seeds}
\small
\begin{tabular}{@{}llrrrr@{}}
\toprule
Model & Seed & $Q$ & New NMSE & Natural NMSE & Future MSE \\
\midrule
Transformer & 71 & 0.9669 & 0.0572 & 0.0567 & 0.2374 \\
& 72 & 0.9515 & 0.0798 & 0.0809 & 0.2374 \\
& 73 & 0.9696 & 0.0559 & 0.0524 & 0.2368 \\
\midrule
Pooled & 71 & 0.8646 & 0.1898 & 0.1770 & 0.2579 \\
& 72 & 0.8897 & 0.1636 & 0.1513 & 0.2539 \\
& 73 & 0.8867 & 0.1423 & 0.1364 & 0.2486 \\
\bottomrule
\end{tabular}
\end{table*}

\paragraph{Variation across histories.}
Table~\ref{tab:phase-seeds} reports each training seed. At $45^\circ,135^\circ,225^\circ,315^\circ$ the Transformer's mean NMSE across seeds is 0.0766, 0.0594, 0.0556 and 0.0657.

\paragraph{Estimating coefficients from history.}
Suppose the basis $\Phi=(\phi_1,\phi_2)^\top$ is known. With $c=0.45/\sqrt{2}$, the coefficient vector is $a=c(\cos\varphi,\sin\varphi)^\top$. From the reverse density above, a transition $(U,V)$ gives
\[
 T=\tfrac12\operatorname{sign}(V)\Phi(U),
 \quad \mathbb E[T\mid V,\varphi]=a,\quad
 \|T\|^2=\tfrac12 .
\]
By the Markov property, conditioning also on the observations after $V$ preserves this expectation. Hence the errors $T-a$ from distinct transitions are uncorrelated. Averaging $T$ over $n$ complete transitions gives expected squared coefficient error $(1/2-c^2)/n$. For independent uniform queries, orthonormality gives the same prediction error relative to the true mean, or population NMSE $(1/2-c^2)/(nc^2)$. This calculation uses knowledge of the basis. The Transformer learns from raw observations and noisy successors.

%% file: sections/pattern_appendix.tex
\section{Transfer Across State Patterns and Lags}
\label{app:patterns}

\paragraph{Shared protocol.}
Magnitudes are independent uniform draws on $[0,1]$. Each pattern assigns a sign to each equal-width magnitude bin. At lag $d$, the source lies $d$ steps before the target. With probability 0.9 the target sign equals the source sign times the sign assigned to the source bin, giving conditional mean magnitude 0.4. Each chain starts with a fair sign. We balance each pattern with its opposite. Opposite systems share the final $d$ observations and all queries. We sample earlier signs backwards with the same transition probabilities and take suffixes for shorter inputs. Future MSE uses the unchanged history and noisy successor.

We use the Transformer, batch size and optimizer of Appendix~\ref{app:phase} and score the final weights. Conditions share initializations, random draws and length schedules. Each query uses the same prefix with no access to other queries. We cache the prefix for scalar inputs and recompute the full input for the coverage tests. We average scores over two initializations and symmetric conditions within each random layout, then over six layouts. For 95\% intervals we resample six whole paired layouts 10,000 times.

\subsection{Exceptions and orthogonal patterns}

\paragraph{Training on scalar observations.}
We train for 8,192 updates at lag one with eight bins, predicting one noisy successor per window on the length schedule of Appendix~\ref{app:phase}. We number Walsh rows from zero in natural Hadamard order. Each layout applies a shared random column permutation and independent column signs. Half the batch samples rows 0--1 or 2--3 uniformly. The rest samples rows 4--7, a second basis for their span, or both bases equally. We form each second basis by subtracting each row from half the sum of its quartet.

\begin{table}[t]
\caption{Direction accuracy (\%) compares signs of conditional means. Changed, Other and Select use one-bin variants of patterns seen in training. Select scores the most likely training pattern on the changed bin. Orthogonal uses the unedited held-out patterns. All columns except Select report Transformer results. NMSE scores query means and MSE scores noisy successors.}
\label{tab:pattern-exceptions}
\centering
\small
\begin{tabular*}{\columnwidth}{@{\extracolsep{\fill}}rrrrrrr@{}}
\toprule
& \multicolumn{3}{c}{One bin reversed} & \multicolumn{3}{c}{Orthogonal}\\
\cmidrule(lr){2-4}\cmidrule(l){5-7}
$L$ & Changed & Other & Select & Sign & NMSE & MSE\\
\midrule
1   & 50.0 & 50.0 & 50.0 & 50.0 & 1.002 & 0.330\\
8   & 60.0 & 60.4 & 56.3 & 58.9 & 0.980 & 0.319\\
32  & 77.5 & 78.5 & 20.0 & 76.6 & 0.658 & 0.272\\
128 & 88.9 & 89.7 &  0.3 & 88.4 & 0.338 & 0.226\\
256 & 90.6 & 91.7 &  0.0 & 90.6 & 0.276 & 0.218\\
\bottomrule
\end{tabular*}
\end{table}

\paragraph{When familiarity helps.}
We test each row pair and its variants with one bin reversed, balancing the altered bin. Each test uses 128 history pairs per layout and two fresh magnitudes per bin at both signs as terminal queries. At $L=256$, including the tested pair in training reduces NMSE from 0.276 to 0.228 on the original patterns. On variants, NMSE changes from 0.250 to 0.253 for rows 0--1 and 0.270 to 0.220 for rows 2--3. Selecting the pattern that best matches complete prefix transitions, averaging ties, misses every exception to a familiar pattern at this length (Table~\ref{tab:pattern-exceptions}).

\paragraph{What a fixed combination can predict.}
The two omitted rows are orthogonal to any linear combination of training patterns with coefficients fixed across queries for each history. Equal bin weights give minimum NMSE 1 even with the answers available. All 72 fits score below 1 at $L=256$. A post hoc check also bounds sign accuracy. The omitted rows agree on four bins and disagree on four. Orthogonality to both forces the sum of products with the target to vanish within each group. At most three signs per group can match, counting zeros as half. Of 72 fits, 68 exceed this 75\% bound. Averaging within each of the six layouts gives accuracies of 86.6--94.2\%. Nonlinear combinations remain possible. Given bin boundaries, multiplying the query sign by half the mean product of successive signs for prefix transitions starting in its bin gives NMSE 0.018, using zero for empty bins.

Mixing bases increases the number of signed patterns from 12 to 20 at fixed span and reduces repetitions per auxiliary pattern. At $L=256$ the two single bases and their mixture give orthogonal NMSE 0.266, 0.296 and 0.265. The mixture beats both in two of six layouts.

\subsection{Coverage at a fixed number of patterns}

\paragraph{Input and supervision.}
In an initial study with scalar inputs and one target per window, wider pattern coverage gave inconsistent gains and models failed to learn familiar lag assignments. On fresh layouts we supply each sign and its signed one-hot bin vector, withholding pattern and lag labels. A linear map embeds the last seven observations with zero padding on the left. We train for 4,096 updates on every next observation from prefix length eight onward. Each block of eight updates uses lengths 8, 32, 128 and 256 twice each in random order.

\paragraph{Pattern coverage.}
At lag one with 16 bins we again randomly permute and sign columns. Rows 0 and 12 share half the batch. The rest is uniform over eight rows. Let $U$ and $V$ denote rows 4--7 and 8--11, with primes marking second bases. Narrow models see $(U,U')$ or $(V,V')$, wide models $(U,V)$ or $(U',V')$. Each model sees 20 signed patterns. The two sides match total exposure per pattern. The span grows from six to ten dimensions and pattern correlations also change.

For each pair of indices $1\le i<j\le 3$ we test the second basis of rows $i,j,i+12,j+12$. Each new pattern disagrees with every training pattern in eight bins. We balance the 12 new rows across 192 history pairs and query one fresh magnitude per bin at both signs.

\begin{table}[t]
\caption{New patterns at lag one, averaged over six layouts. Narrow and wide average model scores. The ensemble averages both narrow forecasts per initialization before scoring. Counts use the majority sign product per bin at the known lag, with zero for ties.}
\label{tab:pattern-coverage}
\centering
\small
\begin{tabular*}{\columnwidth}{@{\extracolsep{\fill}}lrrrr@{}}
\toprule
$L$ & Narrow & Ensemble & Wide & Counts\\
\midrule
\multicolumn{5}{l}{Direction accuracy (\%, higher is better)}\\
8   & 49.8 & 48.7 & 49.5 & 62.3\\
32  & 56.1 & 56.7 & 64.6 & 85.8\\
128 & 62.6 & 64.6 & 79.4 & 99.3\\
256 & 63.9 & 66.5 & 81.9 & 100.0\\
\midrule
\multicolumn{5}{l}{NMSE on new states (lower is better)}\\
8   & 1.390 & 1.283 & 1.287 & 0.858\\
32  & 1.444 & 1.240 & 1.046 & 0.372\\
128 & 1.119 & 0.954 & 0.623 & 0.021\\
256 & 0.971 & 0.859 & 0.518 & 0.001\\
\midrule
\multicolumn{5}{l}{Future MSE (lower is better)}\\
8   & 0.412 & 0.396 & 0.395 & 0.306\\
32  & 0.407 & 0.373 & 0.342 & 0.230\\
128 & 0.365 & 0.337 & 0.283 & 0.183\\
256 & 0.344 & 0.325 & 0.268 & 0.179\\
\bottomrule
\end{tabular*}
\end{table}

\paragraph{Transfer at 256 observations.}
The wide models reduced NMSE by 0.453 $[0.309,0.587]$ and future MSE by 0.0755 $[0.0456,0.1055]$ (Table~\ref{tab:pattern-coverage}). The two narrow conditions gave NMSE 0.979 and 0.963, the wide conditions 0.506 and 0.530. One of 24 wide fits exceeded 1. Wide models beat the narrow ensemble on average in six layouts for NMSE and five for future MSE. The six untransformed rows gave similar NMSE (0.971 narrow, 0.517 wide).

\input{sections/evidence_appendix}

\subsection{Transfer across lags}
\paragraph{Lag coverage.}
With eight bins we hold out lags 4, 5 and 6 in turn. We permute bins and shuffle Walsh rows 1--4 for training and 5--7 for testing. Each narrow model assigns all four training rows to one remaining lag. Wide models split the rows equally across lags and swap assignments. Each model sees eight signed patterns equally often. At the omitted lag we test 384 history pairs each for new and familiar patterns. Each training lag has 192 pairs covering all training rows. In models trained at both lags this lets us compare the original assignment with its reversal. Queries vary only the source magnitude, once per bin.

\paragraph{Familiar systems.}
Before examining transfer we tested the common state patterns or the exact training assignments at $L=256$. Each condition required mean NMSE at most 0.50, future MSE at most 0.26, direction accuracy at least 75\% and NMSE below 0.50 in at least five layouts. All 16 passed, with mean NMSE 0.0007--0.0014, future MSE 0.163--0.182 and accuracy above 99.9\%. We retained all 192 fits.

\begin{table}[t]
\caption{New patterns at an omitted lag, $L=256$. Both groups score worse than predicting zero (NMSE 1). Counts select the lag from history.}
\label{tab:pattern-lags}
\centering
\small
\begin{tabular*}{\columnwidth}{@{\extracolsep{\fill}}rrrrrr@{}}
\toprule
& \multicolumn{2}{c}{NMSE} & \multicolumn{3}{c}{Direction accuracy (\%)}\\
\cmidrule(lr){2-3}\cmidrule(l){4-6}
Lag & Narrow & Wide & Narrow & Wide & Counts\\
\midrule
4 & 1.303 & 1.284 & 50.0 & 50.0 & 100.0\\
5 & 1.304 & 1.298 & 50.0 & 50.1 & 100.0\\
6 & 1.299 & 1.298 & 50.0 & 50.0 & 100.0\\
\bottomrule
\end{tabular*}
\end{table}

Accuracy stayed near chance at all three omitted lags (Table~\ref{tab:pattern-lags}), even for familiar patterns (49.9--50.1\%). Wide models scored 49.9\% on new pairings of familiar patterns and lags. The counting reference predicts 0.4 times the source sign times the majority sign product in its bin. For each query it fits these majorities at lags 4--6 on the first half of their common target times, selects by later sign agreement, refits on all available transitions and averages tied winners. With this information it recovers every direction at the omitted lags.

%% file: sections/evidence_appendix.tex
\subsection{How an edit affects other bins}
\label{app:evidence}

\paragraph{Paired histories.}
We freeze the 48 lag-one coverage models. We undo the column permutation and signs to index the bins. Each new pattern assigns the same sign to both bins of each donor pair $(a,b)$, where $a=0,\ldots,7$, $b=a\oplus12$ and $\oplus$ denotes bitwise exclusive or.

When both bins occur as sources, we sample one outgoing transition uniformly from each. In the first history we impose an error at $a$ and a correct transition at $b$. In the second we reverse the assignment. Each assignment has probability $0.1\times0.9$ under the generator. We reconstruct signs backwards from the same terminal value, fixing magnitudes and all other transition sign products. Positions match across opposite systems and models within a layout but are redrawn at each length. At $L=8,32,128,256$, respectively, 2,230, 13,802, 18,428 and 18,432 combinations of history and donor pair qualify across six layouts.

\paragraph{Direction of the response.}
We query both histories at identical magnitudes with the terminal sign. In bin $j$, multiply the first forecast minus the second by the query sign, the column sign of $j$ and the shared donor sign after undoing the layout. Divide by 0.8, the gap between opposite conditional means, to obtain $\Delta_j$. The response to queries $(i,j)$ is $(\Delta_i-\Delta_j)/2$.

Table~\ref{tab:bin-edits} lists the narrow collections $(U,U')$ and $(V,V')$ under positive and negative links, then the wide collections $(U,V)$ and $(U',V')$. The donor response $D$ uses $(b,a)$. The linked response $B$ uses $(u,v)=(a\oplus4,a\oplus8)$. Under narrow $U$, their training correlations with $a$ are $(-0.5,+0.5)$ and with $b$ are $(+0.5,-0.5)$, weighted by exposure. These reverse under narrow $V$ and vanish under both wide conditions. The unrelated bins $(a\oplus5,a\oplus9)$ have zero correlation with either donor throughout.

At $L=256$, the mean linked response is 0.1704 higher for narrow $U$ than for narrow $V$ (95\% interval $[0.1675,0.1735]$). The gap is 0.1701 on the 2,230 combinations shared across lengths. The excess absolute response to linked over unrelated bins (Table~\ref{tab:bin-edits}) ranges across layouts from 0.04538 to 0.04892 for narrow models and from $-0.00091$ to 0.00076 for wide models.

\paragraph{A prediction from the training patterns.}
Walsh rows 4--7 change sign under $\oplus4$ and retain it under $\oplus8$. Rows 8--11 do the reverse. Rows 0 and 12 agree within each pair. Thus each narrow training row $r$ satisfies $r_u-r_v=s(r_b-r_a)$ with $s=1$ for $U$ and $-1$ for $V$. Linear combinations with weights shared across queries predict $B=sD$ per edit, even with different weights per history.

We checked this prediction post hoc. For each edit the squared distances to the line and to the origin are $(B-sD)^2/2$ and $B^2+D^2$. On common support the ratio of their means rises with length (1.48\%, 8.18\%, 13.01\%, 15.77\%). It rises in all six layouts. On the full sample at 256, mean $|B-sD|$ is 0.06569, versus 0.18453 with the opposite sign.

\paragraph{Error outside the training span.}
For a separate post hoc analysis we use all unedited histories and the 16 queries with the terminal sign. We remove query and column signs from forecasts $f$ and conditional means $t$ without rescaling. Let $\Pi$ project orthogonally onto the ten dimensions spanned by all training patterns together. By construction $\Pi t=0$, so query MSE splits as
\[
\frac{\|f-t\|^2}{16}
=\frac{\|\Pi f\|^2}{16}
+\frac{\|f-\Pi f-t\|^2}{16}.
\]
The second term equals 0.16 for any forecast in the span. At $L=256$, moving from narrow to wide models lowers query MSE from 0.15558 to 0.08281. The second term contributes 0.05940 of the 0.07277 reduction (81.6\%, range 74.9--93.8\% across layouts). From 8 to 256 observations the wide advantage grows by 0.05850 outside the span and 0.05638 overall. Both grow in every layout.

Alternatively, split query MSE into error on pair means and the average squared half-difference within pairs. At 256, the first accounts for 93.9\% of the same reduction in query MSE. The second falls by 0.00447 (6.1\%), improving in four layouts. Both splits concern conditional means across bins. Future MSE scores a noisy successor at the original state.

%% file: sections/formation_appendix.tex
\section{Training Trajectories and Frozen Features}
\label{app:formation}

\paragraph{Switching the training signal.}
We use the Transformer, optimizer, length schedule and three seeds in Appendix~\ref{app:phase}. Within each seed the matched and independent conditions share initial weights, terminal states and sampled targets at each update. Changing the phase that generates the earlier observations preserves the distribution of histories. The first switch at 1,024 updates retains the optimizer state. For the three groups compared during recovery, we start a fresh AdamW optimizer after update 2,048, continuing the same global learning-rate schedule. The fresh network enters at this point with its original initial weights. All groups receive 2,048 more updates. We evaluate frozen copies at each checkpoint.

\paragraph{Forecasts and probes.}
For the forecast curves we sample 128 pairs per phase magnitude. Each pair shares its endpoint and 32 new states drawn independently from the endpoint's successor law. Each prediction uses 254 earlier points, the shared endpoint and one new state. Queries are processed separately. We center the predicted and true differences within each pair as in Eq.~\eqref{eq:state-score}. At $x_*=\pm 0.5$, the cosine term multiplying $\sin\varphi$ vanishes, so the two phases give identical distributions for the query.

\paragraph{What knowing the quadrant gives.}
The four intermediate phases in Section~\ref{sec:phase} have one phase per quadrant. Here each of two quadrants contains three possible phases. Suppose a predictor knows the true quadrant, hence the sign of $\varphi$, as well as the endpoint $x_*$ and a single new state $x$. The three magnitudes $\theta$ are equally likely before observing $x$. Only the sign of $x$ carries information about $\theta$. Write $r=-\mathrm{sign}(x_*x)$. By Eq.~\eqref{eq:phase},
\[
 p_r(\theta)=\Pr(r\mid\theta)=\tfrac12+0.45r\cos\theta .
\]
With equal prior weights, the posterior weights are proportional to $p_r(\theta)$. Let $m_r$ be the posterior mean of $(\cos\theta,\sin\theta)$. On either half of the state interval the sine and cosine in Eq.~\eqref{eq:phase} have zero cross moment and equal mean square. Averaging over both halves gives minimum population NMSE $1-\sum_{r=\pm1}\Pr(r)\|m_r\|^2=0.09284$, where $\Pr(r)$ averages $p_r(\theta)$ over the three angles. Each prediction uses a single query.

We compare this reference with the full, uncentered forecast errors on the six phases. After 4,096 continuously matched updates, NMSE is 0.036, 0.070 and 0.053 for the three seeds. In order of increasing $\theta$, the three-seed means are 0.050, 0.065 and 0.045, compared with 1.003, 1.003 and 1.002 under independent training. These values use both signs and all 32 queries for every pair. They measure discrimination among the tested phases within a quadrant. Discrete identification of the six phases would also suffice here.

\paragraph{Linear probe for $\sin\varphi$.}
At each checkpoint we fit the linear probe by ridge regression on the mean keys and values before the endpoint (64 dimensions each). We standardize the features on 512 histories, 128 at each training phase. An intercept and a squared weight penalty of 0.01 added to mean squared loss give the probe for $\sin\varphi$. We evaluate on 32 independent histories at each of the 12 remaining multiples of $22.5^\circ$ on the circle. Both endpoint signs occur equally often at each phase. Phase labels enter only this diagnostic. At initialization $R^2=0.154$. After 2,048 updates on independent histories alone it is 0.152.

\paragraph{Recovery speed.}
We integrate $Q$ by the trapezoid rule at offsets of 0, 16, 32, 64, 128 and 256 updates and divide by 256. The previously matched model averages 0.846, 0.812 and 0.775 across this interval for the three seeds. Its mean advantage is 0.788 over independent training ($95\%$ interval 0.784--0.791) and 0.811 over fresh weights (0.807--0.814). Subtracting each model's score at the restart gives advantages of 0.791 and 0.814. Across the three phase magnitudes in increasing order the previously matched model averages 0.746, 0.798 and 0.830. The independent control stays below 0.025 in each case.

\paragraph{Cache exchanges during recovery.}
For Section~\ref{sec:reread} we freeze the previously matched model at update 2,112, after 1,024 matched, 1,024 independent and 64 further matched updates. We use all 384 forecast pairs above with 32 queries each. For a donor and recipient we exchange keys and values at all layers for either the first 254 positions or the shared endpoint. Unchanged positions keep their original representations. We score the change from the recipient's forecast against the true donor minus recipient contrast using Eq.~\eqref{eq:state-score}. The respective three-seed means are 0.860 and 0.022.

\paragraph{Fitting the prediction layer.}
At update 2,048, we generate new matched histories of length 256 with uniform terminal states, random training phases and noisy successors. We fit an affine function of the scalar forecast by least squares, allowing either sign. We also fit a linear layer with intercept to the 64 features after final layer normalization, standardizing each feature on the fitting set and adding 0.001 times the squared weight norm to mean squared loss. Both fits use the same outcomes. Testing uses a new set of 384 pairs with 32 queries each.

\begin{table}[t]
\caption{Predicting at unseen phases with frozen features. The three $Q$ columns use the original forecast, its affine calibration or a new linear layer. NMSE scores that new layer. We use 8,192 labeled transitions from the four training phases and evaluate on fresh histories at six unseen phases. Values below 0.001 in magnitude round to zero.}
\label{tab:readout}
\centering
\small
\begin{tabular*}{\columnwidth}{@{\extracolsep{\fill}}lrrrr@{}}
\toprule
&\multicolumn{3}{c}{$Q$ (higher is better)}& NMSE\\
\cmidrule(lr){2-4}
Training & Original & Affine & Linear & $\downarrow$ \\
\midrule
Matched, then indep. & $-0.003$ & 0.225 & 0.668 & 0.293\\
Independent only & 0 & 0 & 0 & 0.950\\
Fresh weights & 0 & 0 & 0 & 0.956\\
Matched throughout & 0.933 & 0.936 & 0.941 & 0.064\\
\bottomrule
\end{tabular*}
\end{table}

After the switch to independent histories, the new layer improves $Q$ by 0.443 over scalar calibration (Table~\ref{tab:readout}). Recovery varies across seeds ($Q=0.891,0.875,0.237$).

\paragraph{Best scalar calibration on the test contrasts.}
As a retrospective check we choose the best scalar separately for each seed using the true test contrasts. Centering removes the intercept. Projecting the true contrast onto the original contrast gives a maximum $Q$ equal to their squared cosine similarity. The maxima are 0.759, 0.342 and 0.265, compared with 0.501, 0.071 and 0.103 using only training outcomes. The new layer trained on noisy outcomes exceeds even the retrospective maximum for two seeds and falls below it for the third. Its average gain over calibration fitted to training outcomes has a paired 95\% interval of 0.437--0.448. Intervals here resample whole history pairs within phase magnitude 2,000 times, conditioning on the trained networks and fitted output layers. They quantify variation across test histories. The seed results describe variation across training runs.

%% file: sections/related_appendix.tex
\section{Extended Related Work}
\label{app:related}

\subsection{What pretraining adds to a longer history}

A longer history gives even a model trained on a single dataset more examples of recurring patterns. Linear models such as DLinear and TimePrism \citep{dlinear2023,dai2026timeprism} can combine observations at different lags, while patch Transformers can compare segments of the history \citep{patchtst2023}. Strong supervised models can match pretrained models on some tasks \citep{specialized2025}. A useful comparison therefore holds the test history fixed and varies what the model saw during training.

Pretraining can expose a model to more domains \citep{liu2024timer,goswami2024moment,shi2025timemoe} and to more examples of how earlier observations predict later ones \citep{timerxl2025,tirex2025}. These changes usually occur together. In Section~\ref{sec:domains}, we redistribute the same training windows across models. Shuffling preserves the same set of early segments but changes which segment precedes each target. We can thus vary domain diversity and history pairing separately at a fixed training budget.

\subsection{Which information is available at forecast time}

A history can provide evidence about a system in several ways. A model can combine measurements of related variables \citep{moirai2024,liu2026falcon} or learn dynamics from multiple modalities \citep{dai2026pythia}. Benchmarks spanning many numerical series \citep{gift2024,qiao2026time} allow comparisons across domains. Multimodal datasets also allow the external information about a series to vary \citep{xu2026fidel,chen2026muse}. We hold recent observations fixed and test how forecasts change when the early segment comes from a different series.

The timing of feedback matters too. Retrieving past observations and retaining what was learned from them have different consequences for later decisions \citep{xu2026memo}. After outcomes arrive, online methods can correct future forecasts \citep{dai2026orca} or update the weights a forecasting agent assigns to experts \citep{hu2026timevolve}. A frozen model can also use examples supplied with a query \citep{faw2025incontext}. Our test uses one history throughout, with each query receiving no feedback from the others.

This distinction is especially useful for dynamical systems. Pretrained models can forecast the evolution of previously unseen chaotic systems \citep{zhang2025zeroshotchaotic,lai2026panda}. With a known transition pattern, we can also ask how the same system would evolve from a different current state. We vary that state while holding the history fixed. This exposes errors that a forecast at the observed state alone can miss.